\documentclass[letterpaper,journal]{IEEEtran}
\usepackage{amsmath}
\usepackage{amssymb}
\usepackage{newtxtext,newtxmath} 
\usepackage{booktabs}
\usepackage{array}
\usepackage[caption=false,font=normalsize,labelfont=sf,textfont=sf]{subfig}
\usepackage{textcomp}
\usepackage{url}
\usepackage{verbatim}
\usepackage{balance}
\usepackage{cite}
\usepackage{algorithm}
\usepackage{algorithmic}
\usepackage{graphicx}
\usepackage{siunitx}
\usepackage{xcolor}
\usepackage{microtype}
\usepackage[hidelinks]{hyperref}
\usepackage{orcidlink} 
\usepackage{xcolor}
\newcommand{\rev}[1]{#1}
\begin{document}

\title{\vspace{-12pt}TCSC: Time-Consistent Synchronization and Completion for Bridging the Temporal Sim-to-Real Gap in Embodied Intelligence\vspace{-6pt}}

\author{Yizhe~Chen~\orcidlink{0009-0000-8580-3790}, 
        Zhibo~Pang,~\IEEEmembership{Senior~Member,~IEEE,~\orcidlink{0000-0002-7474-4294}},
        Jia~Wang~\orcidlink{0000-0002-3165-7051},\\
        Yu~Liu,~\IEEEmembership{Member,~IEEE,~\orcidlink{0000-0002-5742-1266}},
        Dapeng~Lan,~\IEEEmembership{Member,~IEEE,~\orcidlink{0000-0003-1104-5039}},
        and~Chuanfen~Feng~\orcidlink{0000-0003-4449-1019}%
\thanks{Manuscript received February 5, 2026. This research was supported in part by the National Natural Science Foundation of China under Grant 72401232 and in part by the Xi'an Jiaotong-Liverpool University (XJTLU) Technical Service under Grant 2024-015. (\textit{Corresponding authors: Zhibo Pang; Jia Wang; Yu Liu; Dapeng Lan; Chuanfen Feng.})}%
\thanks{Y. Chen and C. Feng are with the Sch. of Info. Sci. and Eng., Shandong Normal Univ., Jinan 250358, China (e-mail: chenyizhe0102@gmail.com; fengcf@sdnu.edu.cn).Z. Pang is with the Sch. of Adv. Manuf. and Robotics, Peking Univ., Beijing 100871, China (e-mail: zhibo.pang@pku.edu.cn). J. Wang is with the Sch. of Adv. Technol., Xi'an Jiaotong-Liverpool Univ., Suzhou 215123, China (e-mail: Jia.Wang02@xjtlu.edu.cn). Y. Liu and D. Lan are with the Key Lab. of Networked Control Syst., Shenyang Inst. of Automation, CAS, Shenyang 110016, China (e-mail: \{liu.yu, dapengl\}@ieee.org).}%
}

\IEEEspecialpapernotice{%
  \parbox{0.98\textwidth}{%
    \normalfont\footnotesize
    \centering
    \textbf{Author Accepted Manuscript}\\[2pt]
    Published in \emph{IEEE Transactions on Consumer Electronics},
    vol.~72, no.~4, pp.~12476--12488, Nov.~2026.\\
    Version of record: \href{https://doi.org/10.1109/TCE.2026.3698831}{\texttt{https://doi.org/10.1109/TCE.2026.3698831}}\\[3pt]
    \raggedright
    \textcopyright~2026 IEEE. Personal use of this material is permitted.
    Permission from IEEE must be obtained for all other uses, in any current or future media,
    including reprinting/republishing this material for advertising or promotional purposes,
    creating new collective works, for resale or redistribution to servers or lists,
    or reuse of any copyrighted component of this work in other works.%
  }%
}

\maketitle

\begin{abstract} Temporal misalignment arising from \textbf{heterogeneous hardware sampling rates and network jitter} poses a critical challenge in embodied intelligence, \rev{especially for consumer-grade domestic robots,} creating a fundamental mismatch between the policy's perceived state and the physical world. Standard approaches typically rely on implicit alignment or rigid synchronization, which fail to balance temporal fidelity with information completeness. In this work, we introduce \textbf{Time-Consistent Synchronization and Completion (TCSC)}, a unified protocol designed to mitigate this mismatch without altering policy architectures. We first formalize temporal inconsistency using a Wasserstein-based metric and analyze its impact on joint information structure. Our analysis reveals a non-monotonic trade-off: while tightening history windows improves temporal consistency, excessive strictness degrades performance due to modality dropout. TCSC resolves this by enforcing strict causal synchronization constraints during inference while leveraging offline interpolation-based completion during training to align data distributions end-to-end. \rev{Extensive evaluations across simulated and real-world domestic tasks (e.g., smart home object tidy-up on Cobot Magic)} demonstrate that TCSC significantly improves policy robustness against asynchronous perturbations, outperforming baselines that neglect the temporal structure of multimodal data. \end{abstract}


\section{Introduction}
\IEEEPARstart{R}{ecent} advances in embodied intelligence have enabled robotic policies to learn complex manipulation skills from multimodal observations, ranging from visual streams to proprioceptive states \cite{zhao2023learning}. Generalist policies like Octo \cite{Octo2024RSS} and $\pi_0$ \cite{physicalintelligence2024pi0} have shown remarkable capabilities in handling diverse tasks. Furthermore, large-scale collaborative efforts such as the Open X-Embodiment project \cite{OpenX2024ICRA} have provided large-scale datasets to train these foundation models. State-of-the-art architectures, such as Diffusion Policies \cite{chi2023diffusion} and Transformer-based models like RT-2 \cite{rt2_2023}, typically operate under a strong implicit assumption: that the multimodal inputs fed into the network at time $t$ correspond to the same physical instant. In ideal simulation environments, this assumption holds. \rev{As these foundation models mature, deploying them on \textbf{consumer-grade smart home assistants and domestic robots} has become a highly anticipated trend in consumer electronics. However, in deployed physical systems, especially those using low-cost consumer hardware, this assumption is fundamentally violated.}

\rev{Consumer-grade robotic platforms operate under heterogeneous sampling rates of affordable sensors and home network jitter.} Cameras may capture frames at 30Hz, while force-torque sensors or joint encoders operate at 1kHz or higher. Furthermore, data transmission across distributed operational systems introduces stochastic delays and packet loss. This leads to a critical \textit{Temporal Sim-to-Real Mismatch}: the state representation constructed by the policy lags behind or misaligns with the actual physical state of the environment. Such misalignment is particularly detrimental in high-frequency feedback loops common in end-to-end visuomotor control \cite{Levine2016JMLR}. When a policy acts upon temporally misaligned multimodal data---for instance, pairing an outdated visual frame with current proprioception \cite{zhao2023learning}---the resulting actions can be imprecise or unstable, undermining the robustness of the control loop.

Existing approaches to handling this asynchrony typically rely on heuristic alignment strategies that fail to address the distributional shift caused by asynchrony. The first is \textit{loose alignment}, often employed in large-scale datasets like Open X-Embodiment \cite{OpenX2024ICRA}, where the system simply fetches the latest available message from each sensor. While this maximizes data availability, it introduces significant temporal skew, leading to ``stale'' observations that distort causal reasoning. The second is \textit{strict synchronization}, a prerequisite for Transformer-based architectures like RT-2 \cite{rt2_2023}, which enforces rigid time-window constraints. While this improves temporal consistency, it often results in severe data attrition or ``modality dropout'' \rev{(a phenomenon where strict synchronization forces the discarding of valid sensor data, leading to incomplete input vectors)}, effectively blinding the policy. Consequently, there exists a complex, non-monotonic trade-off between temporal consistency and information completeness: while tighter constraints reduce temporal error, they eventually degrade performance by discarding too much valid data. This relationship remains underexplored in modern diffusion-based \cite{chi2023diffusion} and generalist policies \cite{Octo2024RSS, physicalintelligence2024pi0}.

To bridge this gap, we introduce \textbf{Time-Consistent Synchronization and Completion (TCSC)}, a unified protocol that harmonizes training and inference temporal constraints. TCSC departs from standard practices by explicitly modeling the ``age'' of information. During inference, we enforce a strict causal history window to ensure that actions are based on temporally consistent states, rejecting inputs that violate physical realizability. To mitigate the resulting data sparsity, we propose a training-time completion strategy that utilizes interpolation and motion compensation to reconstruct missing modalities within valid windows. This ensures that the policy is trained on high-fidelity, time-aligned representations, minimizing the distribution shift between offline training and online deployment.
We systematically analyze the impact of synchronization strictness on policy performance. Contrary to the intuition that ``tighter is always better,'' we reveal an inverted-U relationship between the synchronization window size and task success rate. This indicates that an optimal ``sweet spot'' exists where temporal error is minimized without sacrificing essential information mass.

Our main contributions are as follows:
\begin{itemize}
    \item We formalize the problem of temporal misalignment in embodied agents and propose a \textbf{Wasserstein-based Time Consistency (TC) metric}, to quantify the deviation between the empirical delay distribution and the ideal zero-delay distribution. \rev{Unlike traditional applications that measure the distance between two empirical distributions, our metric specifically targets the divergence from the \textit{zero-delay physical prior}. It serves as a \textbf{physical consistency filter} capturing both mean shift and stochastic jitter that standard average-delay metrics overlook.}
    \item We propose \textbf{TCSC}, a plug-and-play protocol that combines \textbf{Wasserstein-aware causal synchronization} during inference with \textbf{trajectory-aware spatiotemporal completion} during training. This approach improves robustness to asynchrony without requiring architectural changes to the policy model.
    \item We conduct extensive evaluations across five simulated tasks in RoboTwin and two real-world platforms (Cobot Magic and Franka FR3). We demonstrate that TCSC significantly outperforms asynchronous baselines, effectively mitigating the adverse effects of hardware sampling heterogeneity and network jitter.
\end{itemize}

\section{Related Work}
\subsection{Cross-Sensor Synchronization}
Precise cross-sensor synchronization is a fundamental prerequisite for reliable state estimation in robotic systems. Prior work has explored software-based approaches, such as EKF-based online temporal calibration, to compensate for time offsets between asynchronous sensors under real-time constraints \cite{BarShalom2001Book}. In distributed and networked settings, communication-aware coordination mechanisms address temporal inconsistencies among asynchronous agents \cite{Yuan2024JSAC}. Beyond software-level correction, wireless time synchronization protocols have demonstrated microsecond-level accuracy even in low-power networks, such as LoRa-based systems \cite{Huan2024TVT}. While these methods significantly reduce raw timestamp discrepancies, they primarily focus on aligning sensor clocks rather than addressing the downstream impact of residual temporal misalignment on perception and decision-making modules.

\subsection{Temporal Robustness in Multi-Sensor Fusion}
Despite synchronization efforts, temporal misalignment remains unavoidable in practical systems due to heterogeneous sensor latencies, transmission jitter, and middleware scheduling. Such misalignment can severely degrade fusion quality, leading to biased state estimates and unstable control behavior. Consequently, many real-world systems rely on middleware-level synchronization strategies, such as ROS message filters and approximate time policies, to mitigate effective time skew. In autonomous driving and mobile robotics, recent surveys comprehensively summarize modern multi-sensor fusion pipelines and their design trade-offs \cite{Wang2024TITS}. For instance, Feng et al. \cite{Feng2021TITS} discuss deep multi-modal detection challenges. Specific modalities like radar-camera fusion \cite{Yao2024TIV} and LiDAR technology \cite{Roriz2022TITS} have also been reviewed. Others focus on 3D detection \cite{Mao2023IJCV} or point cloud fusion \cite{Cui2022TITS}.

End-to-end fusion architectures further integrate multimodal sensory inputs directly into policy learning. Chitta et al. \cite{Chitta2023TPAMI} proposed TransFuser to learn representations via transformer-based fusion. More recently, UniAD \cite{Hu2023CVPR} demonstrated the power of planning-oriented design in driving. Sparse4D v2 \cite{Lin2023ICCV} introduced recurrent temporal fusion to handle sparsity efficiently. To address modality interaction, DeepInteraction \cite{Yang2022NeurIPS} and CMT \cite{Yan2023CVPR} utilize cross-modal transformers to enhance 3D detection robustness. Complementary sensing paradigms, such as event-based vision, offer microsecond-level temporal resolution \cite{Gallego2022TPAMI}. Additionally, cooperative frameworks enhance coverage by leveraging external viewpoints \cite{Arnold2022TITS}. However, these approaches largely assume temporally coherent observations. Recently, Park et al. \cite{Park2025CVPR} proposed a multi-modal expert framework to handle sensor failures, while Jiao et al. \cite{Jiao2024CVPR} explored multi-scale fusion with MSMDFusion to improve detection accuracy.

\subsection{Compensation and Interpolation for Missing or Asynchronous Data}
To cope with asynchronous or missing sensor observations, compensation and interpolation techniques are widely adopted. In the visual domain, video frame interpolation methods—including adaptive separable convolution \cite{Niklaus2017ICCV} and multi-frame estimation \cite{Jiang2018CVPR}—have been shown to improve observation completeness. Trajectory-aware transformer-based models \cite{Liu2023TIP} and pyramid recurrent frameworks \cite{Shen2021TIP} have also been proposed. MEMC-Net \cite{Bao2021TPAMI} utilizes motion estimation. In the context of scene representation, VAD \cite{Jiang2023ICCV} leverages vectorized representations for efficient driving. Similar strategies are employed in multi-sensor fusion to reconstruct missing modalities or align observations across time \cite{liu2023bevfusion}. On the policy side, Q-Transformer \cite{Chebotar2023CoRL} and OpenVLA \cite{Kim2024OpenVLA} explore scalable offline reinforcement learning and vision-language-action models, respectively, which must also contend with real-world data irregularities. Nevertheless, aggressive interpolation can implicitly alter the physical consistency of the reconstructed scene.

\section{Problem Formulation}

\subsection{System and Observation Model}
We consider a multimodal embodied system operating over discrete time steps $t = 1, \dots, T$. The physical state at time $t$ is
\begin{equation}
S_t = \{ S_t^{\mathrm{joint}}, S_t^{\mathrm{image}} \},
\end{equation}
where $S_t^{\mathrm{joint}}$ denotes the robot proprioceptive state (absolute joint angles) and $S_t^{\mathrm{image}}$ denotes the image observation (or image features).
This formulation follows common practice in end-to-end visuomotor policies \cite{Levine2016JMLR}. Similar models are used in robotic grasping \cite{Lenz2015IJRR} and orientation estimation \cite{Bigun1991PAMI}.

The system is observed through $N$ heterogeneous sensors. Let $X_t^{(i)}$ be the observation from sensor $i$ at time $t$, and let the multimodal observation set be
\begin{equation}
X_t = \{ X_t^{(1)}, X_t^{(2)}, \dots, X_t^{(N)} \}.
\end{equation}
Due to different sampling rates, communication delays, and scheduling, the modalities are generally not strictly time-aligned.

\subsection{Temporal Asynchrony and Causality}
Let $t_i^{(k)}$ be the timestamp of the $k$-th sample from sensor $i$. At the system time $t$ (defined by the system clock), the delay of this sample is
\begin{equation}
\delta t_i^{(k)} = t - t_i^{(k)}.
\end{equation}

We focus on causal inference, where the system can only use past observations at time $t$, hence
\begin{equation}
\delta t_i^{(k)} \ge 0.
\end{equation}

In the remainder, we use $\delta t_i(t)$ to denote the delay of the observation from modality $i$ that is actually used at decision time $t$ under a given synchronization rule.

\subsection{Theoretical Modeling of Delay Distributions}
To understand the nature of asynchrony, we formalize the distinction between the ideal and real-world delay distributions.

\paragraph{Ideal system-level delay distribution}
In the ideal case, all sensors are aligned to the same system time:
\begin{equation}
\delta t_i = 0, \quad i = 1, \dots, N.
\end{equation}
The corresponding ideal delay distribution is the degenerate distribution at zero:
\begin{equation}
P_{\mathrm{ideal}}(\delta t) = \delta(\delta t),
\end{equation}
where $\delta(\cdot)$ denotes the Dirac delta function.

\paragraph{Real-world empirical delay distribution}
In practice, delays are stochastic. Within a dataset constructed under a synchronization constraint $H$, we collect all causal delay samples $\Delta T(H)$ and estimate the empirical delay distribution:
\begin{equation}
P_{\mathrm{sync}}(\delta t; H).
\end{equation}
The divergence between $P_{\mathrm{sync}}$ and $P_{\mathrm{ideal}}$ characterizes the severity of the \textit{Temporal Sim-to-Real Mismatch}.

\subsection{Problem Statement}
Given an asynchronous multimodal sensor stream $\{X_t\}$ where observations arrive with stochastic delays $\delta t_i$, the objective is to learn a policy $\pi$ that maximizes the task success rate $R(\pi)$.

The fundamental challenge is a bi-objective conflict:
\begin{enumerate}
    \item \textbf{Minimizing Temporal Mismatch}: The policy requires inputs that are tightly aligned with the current physical state to ensure causal consistency.
    \item \textbf{Maximizing Information Completeness}: The policy requires inputs with rich information content to maintain a robust state representation.
\end{enumerate}

Standard approaches fail to satisfy both simultaneously: loose alignment yields high information completeness but poor temporal consistency, while strict filtering improves temporal consistency but degrades information completeness (due to modality dropout).
The problem is thus to find a mechanism $\mathcal{F}$ that transforms the raw stream into a synchronized representation $\hat{X}_t$ that optimally balances temporal alignment and information integrity, thereby enabling the policy to achieve optimal performance. The key mathematical notations used throughout this paper are summarized in Table~\ref{tab:notation}.

\begin{table}[htbp]
\caption{Notation}
\label{tab:notation}
\centering
\footnotesize
\begin{tabular}{ll}
\toprule
\textbf{Symbol} & \textbf{Meaning} \\
\midrule
$t$ & system time (policy inference / control step) \\
$X_t^{(i)}$ & observation of sensor/modality $i$ at time $t$ \\
$\delta t_i(t)$ & delay of modality $i$ used at time $t$ \\
$H$ & history-window size for strict synchronization \\
$\mathrm{TC}(H)$ & time-consistency metric under window $H$ \\
$W$ & temporal window length for representation metrics \\
$\mathcal{I}_{\mathrm{total}}$ & total information proxy (log-det of covariance) \\
$\rho$ & missing percentage per time step \\
\bottomrule
\end{tabular}
\end{table}

\section{Methodology}

\begin{figure*}[t]
    \centering
    \includegraphics[width=0.95\linewidth]{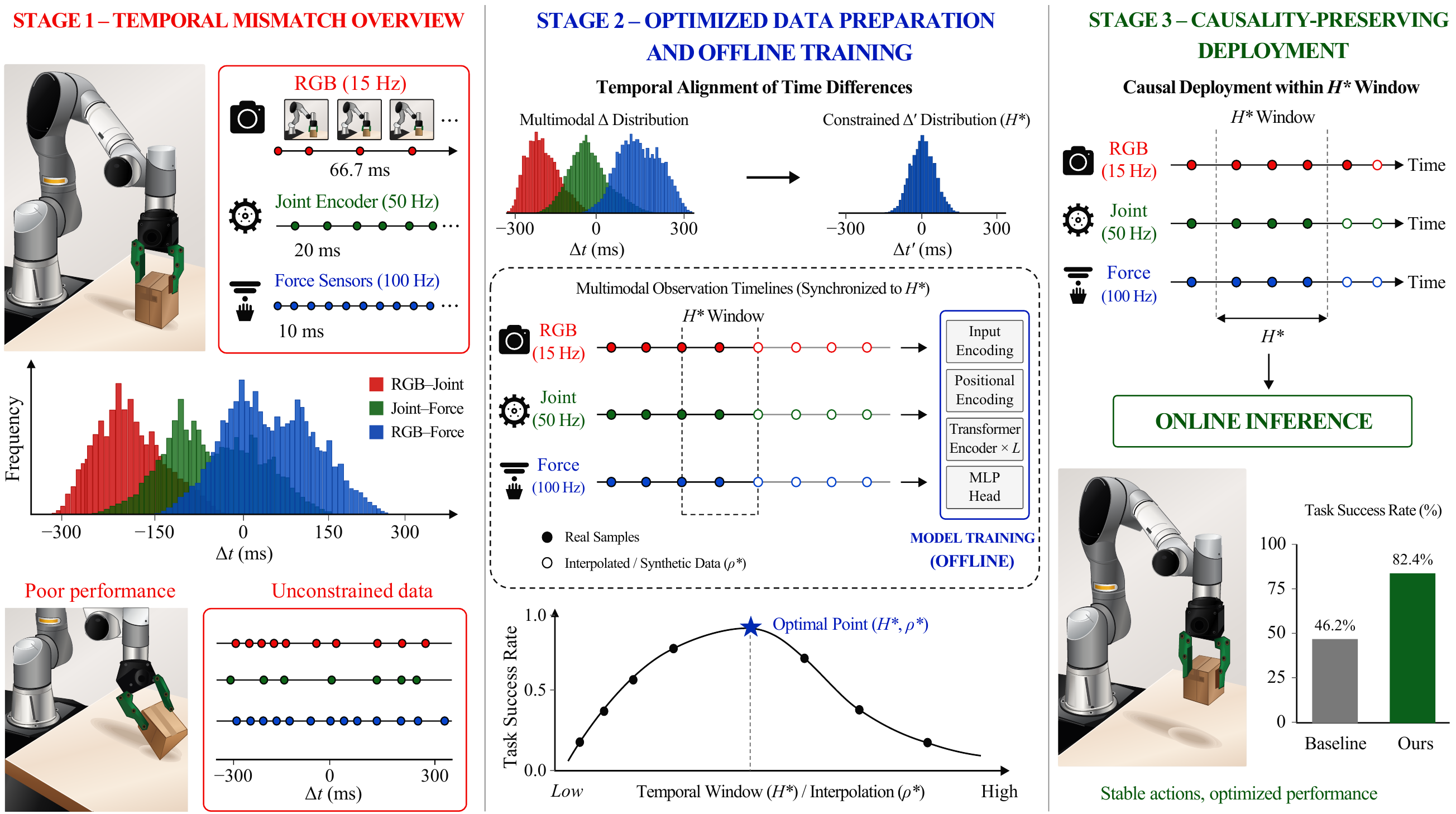}
    \caption{\rev{\textbf{Framework Overview of TCSC.} The framework mitigates temporal mismatch through three stages. \textbf{Stage 1: Asynchronous Input}: Heterogeneous sensors generate multimodal streams subject to network jitter. \textbf{Stage 2: Strict Synchronization}: A causal sliding window paired with a Wasserstein distance constraint filters excessively delayed packets, inducing modality dropout. \textbf{Stage 3: Information Completion}: An offline trajectory-aware completion module interpolates missing data, restoring information completeness before policy training.}}
    \label{fig:method_overview}
\end{figure*}

\subsection{TCSC Protocol Overview}
We propose \textbf{Time-Consistent Synchronization and Completion (TCSC)}, a unified protocol to mitigate information--world mismatch.
As shown in Fig.~\ref{fig:method_overview}, the TCSC framework operates through a causal chain spanning three stages:

\begin{itemize}
    \item \textbf{Stage 1: Temporal Mismatch Identification}. 
    The system $S_t$ integrates heterogeneous sensors with varying sampling rates. The unconstrained empirical delay distribution deviates from the ideal physical state, creating a ``Temporal Sim-to-Real Mismatch''.
    
    \item \textbf{Stage 2: Optimized Data Preparation and Offline Training}. 
    We introduce a synchronization strategy based on the Wasserstein distance $W_2$ to minimize the Time Consistency (TC) metric. Simultaneously, a trajectory-aware completion module $\Phi_{\text{interp}}$ is applied to restore the ``information volume'' $\mathcal{I}_{\text{total}}$. We identify the optimal history window $H^*$ and interpolation ratio $\rho^*$ via task-level ablation and train the policy on this optimized dataset.
    
    \item \textbf{Stage 3: Causality-Preserving Deployment}. 
    During online inference, the system utilizes the optimized Wasserstein constraint $\epsilon^*$ while strictly adhering to causality ($\delta t \ge 0$). Crucially, we \textbf{do not} perform interpolation online. This ensures stable multimodal alignment and high success rates.
\end{itemize}

\subsection{Wasserstein-Aware Synchronization Strategy}
\begin{figure}[htbp]
    \centering
    \includegraphics[width=\linewidth]{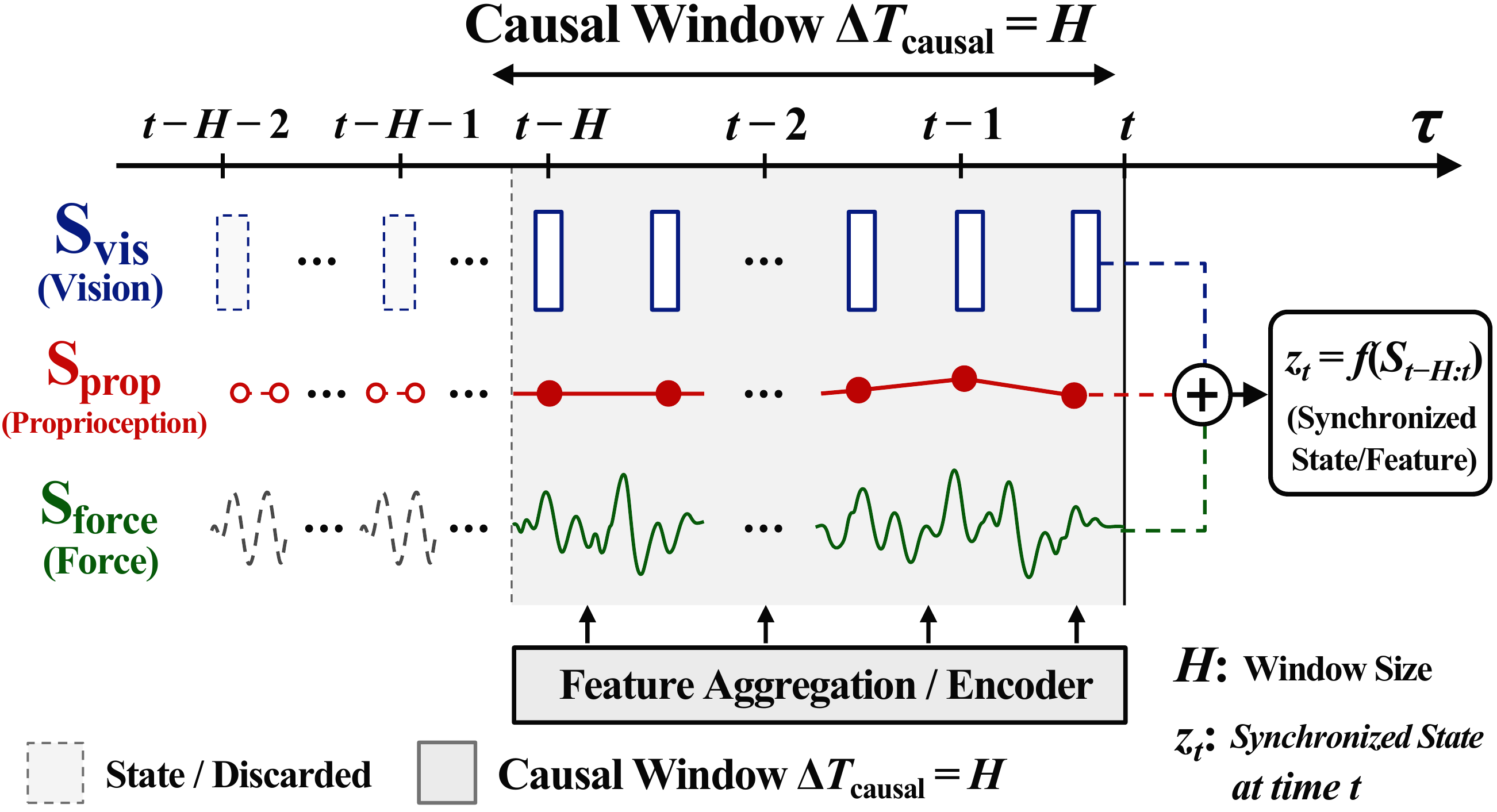}
    \caption{\rev{\textbf{Detailed Mechanism of Wasserstein-Aware Synchronization.} The synchronization module enforces a sliding history window $[t-H, t]$. The Wasserstein constraint $\epsilon$ acts as a secondary filter on the RMS delay, ensuring the multimodal set $X_t$ is tightly aligned with the physical state $S_t$.}}
    \label{fig:sync_mechanism}
\end{figure}

To explicitly minimize the Temporal Sim-to-Real Mismatch quantified by the Time Consistency (TC) metric, we adopt a \textbf{Wasserstein-Aware Synchronization} strategy (Fig.~\ref{fig:sync_mechanism}).

\paragraph{Mechanism}
Instead of a hard worst-case window, we constrain the second-order Wasserstein distance between the current observation's delay distribution and the ideal zero-delay distribution.
For a multimodal observation $X_t$ with delays $\{\delta t_i(t)\}_{i=1}^N$, the empirical delay distribution is $P_t = \frac{1}{N} \sum_{i=1}^N \delta(\delta t_i(t))$. The constraint is defined as:
\begin{equation}
W_2(P_t, P_{\mathrm{ideal}}) = \sqrt{\frac{1}{N} \sum_{i=1}^N |\delta t_i(t)|^2} \le \epsilon.
\end{equation}
This effectively bounds the root-mean-square (RMS) temporal error, allowing for flexible handling of individual sensor jitters while maintaining global consistency.

\paragraph{Implementation}
We implement this via a causal buffer lookup. At inference time, this ensures that the policy acts on a \textit{Wasserstein-ball} of valid observations.

\begin{figure}[t]
    \centering
    \includegraphics[width=\linewidth]{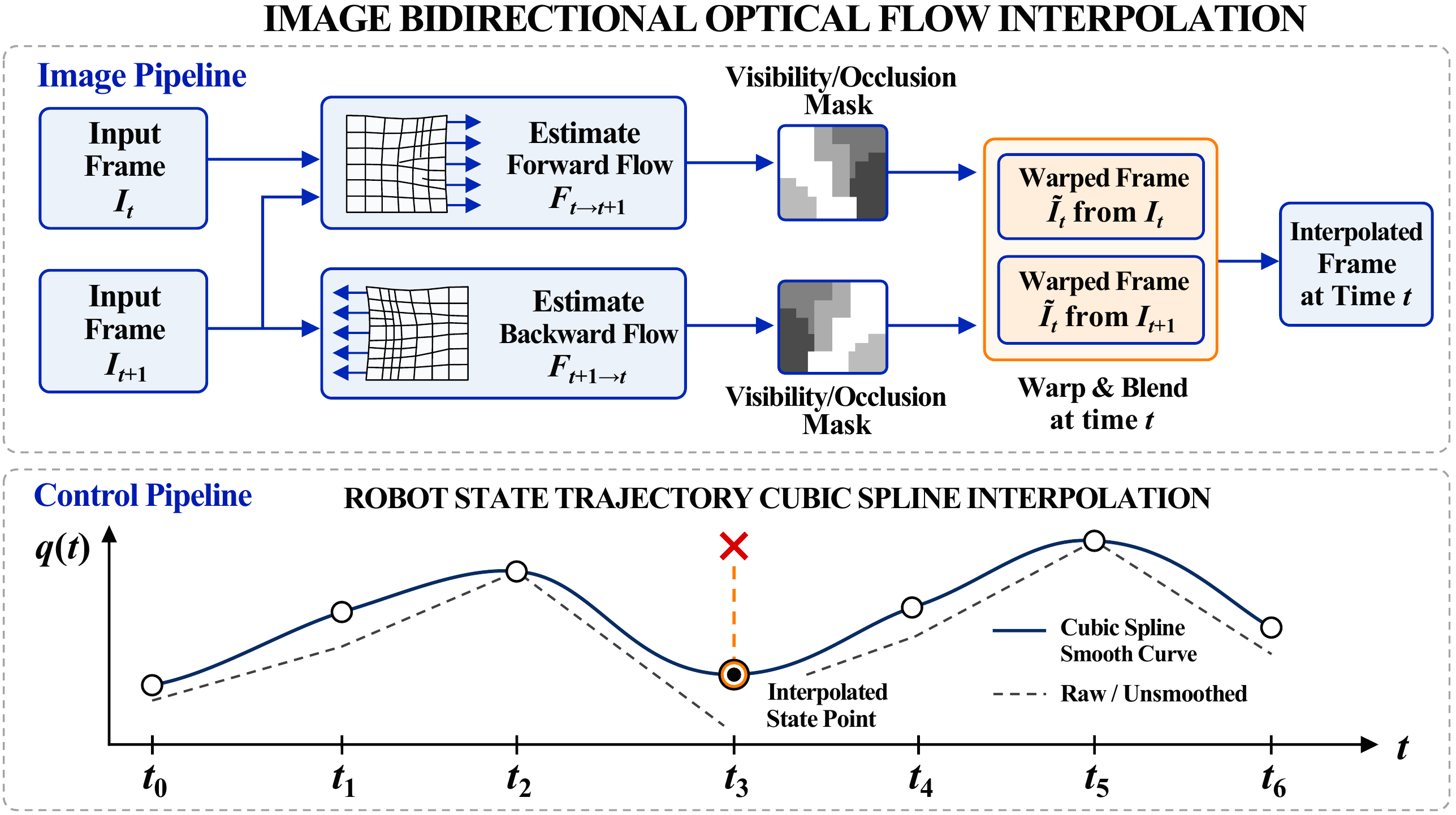}
    \caption{Overview of the completion pipeline. RAFT for images and splines for states. This process restores the Information Structure metrics ($\mathcal{I}_{\mathrm{total}}$) as analyzed in experiments.}
    \label{fig:completion_pipeline}
\end{figure}
\subsection{Interpolation-Based Completion Strategy}
To counteract the information loss caused by strict synchronization (which would be reflected as a drop in $\mathcal{I}_{\mathrm{total}}$), we apply offline completion (Fig.~\ref{fig:completion_pipeline}).

\paragraph{Mechanism}
We generate a completed dataset $\mathcal{D}_{\mathrm{interp}}$ by filling in missing values in $\mathcal{D}_{\mathrm{strict}}(H)$.
This step is critical for training robust representations but is \textbf{not} applied at inference time (to strictly preserve causality).

\paragraph{Implementation Details}
\begin{itemize}
    \item \textbf{Images}: We use RAFT-based bidirectional optical flow to warp neighboring frames to the target timestamp $t$. \rev{We select RAFT over traditional optical flow methods due to its superior robustness against large displacements and occlusions, which are common in low-frame-rate robotic manipulation.}
    \item \textbf{States}: We use cubic spline interpolation to fit smooth trajectories for joint angles. \rev{Unlike linear interpolation, cubic splines ensure continuous second-order derivatives (acceleration), maintaining physical consistency with the robot's dynamics control.}
\end{itemize}

\subsection{Proposed Theoretical Metrics}
To formally characterize the trade-off between temporal alignment and information integrity, we introduce two theoretical measures. These metrics guide the design of our TCSC protocol.

\paragraph{1. Temporal Consistency (TC) Measure}
We quantify the deviation of the empirical delay distribution from the ideal physical state using the second-order Wasserstein distance $W_2$:
\begin{equation}
\mathrm{TC}(X_t)
=
W_2\big(P_{\mathrm{empirical}}(\delta t),\; P_{\mathrm{ideal}}(\delta t)\big)
=
\sqrt{ \mathbb{E}[\delta t^2] }.
\end{equation}
This metric characterizes the \textbf{temporal quality} of an observation. \rev{Crucially, rather than acting as a standard statistical alignment tool that simply matches two observed distributions, our formulation serves as a \textbf{physical consistency filter}. By anchoring the metric to the degenerate ideal distribution (zero delay), a lower $\mathrm{TC}$ explicitly guarantees tighter alignment with the causal, zero-delay physical prior required for high-frequency control.}

\paragraph{2. Information Completeness Measure}
To characterize the \textbf{information integrity} of the observations, we analyze the covariance spectrum of the joint representation.
We approximate the ``information volume'' using the log-determinant of the covariance matrix $C$:
\begin{equation}
\mathcal{I}_{\mathrm{total}}
=
W \cdot \log \det(C + \varepsilon I).
\end{equation}
This metric allows us to monitor whether observations suffer from information collapse (e.g., due to missing modalities).

\subsection{Joint Optimization of Synchronization and Completion}
TCSC is not merely a combination of two independent modules; rather, synchronization ($H$) and completion ($\rho$) are fundamentally coupled.
A tighter synchronization window $H$ improves Temporal Consistency (reducing $\mathrm{TC}$) but exacerbates Modality Dropout, which in turn degrades Information Structure (reducing $\mathcal{I}_{\mathrm{total}}$). Completion ($\rho$) serves as the compensatory mechanism to restore $\mathcal{I}_{\mathrm{total}}$, enabling the system to tolerate tighter $H$.

Therefore, finding the optimal operating point requires a joint optimization over the parameter space $(H, \rho)$. \rev{Because the temporal consistency objective and the information completion objective inherently conflict, this forms a non-convex bi-objective optimization problem. We formulate this as maximizing the task success rate $R$ to find a Pareto-optimal solution:}
\begin{equation}
(H^*, \rho^*) = \arg\max_{H, \rho} R(\pi_{\mathrm{TCSC}}(H, \rho)).
\end{equation}

\begin{algorithm}[!h]
\caption{\rev{TCSC Joint Optimization Strategy}}
\label{alg:joint_opt}
\begin{algorithmic}[1]
\STATE \textbf{Input:} Validation Set $\mathcal{D}_{val}$, Range $\mathcal{H}$, Range $\mathcal{R}$
\STATE \textbf{Output:} Optimal pair $(H^*, \rho^*)$
\STATE \textbf{Stage 1: Synchronization Sweep}
\STATE Initialize $R_{best} \leftarrow 0$, $H^* \leftarrow \infty$
\FOR{$H \in \mathcal{H}$}
    \STATE Evaluate policy $\pi(H, \rho=0)$ on $\mathcal{D}_{val}$
    \STATE $R_{curr} \leftarrow \text{SuccessRate}(\pi)$
    \IF{$R_{curr} > R_{best}$}
        \STATE $R_{best} \leftarrow R_{curr}$, $H^* \leftarrow H$
    \ENDIF
\ENDFOR
\STATE \textbf{Stage 2: Completion Refinement}
\STATE Fix $H = H^*$
\FOR{$\rho \in \mathcal{R}$}
    \STATE Generate completed dataset $\mathcal{D}_{interp}(H^*, \rho)$
    \STATE Train $\pi(H^*, \rho)$, Evaluate on $\mathcal{D}_{val}$
    \STATE $R_{curr} \leftarrow \text{SuccessRate}(\pi)$
    \IF{$R_{curr} > R_{best}$}
        \STATE $R_{best} \leftarrow R_{curr}$, $\rho^* \leftarrow \rho$
    \ENDIF
\ENDFOR
\RETURN $(H^*, \rho^*)$
\end{algorithmic}
\end{algorithm}

We adopt a two-stage search strategy to efficiently identify this optimum (Algorithm~\ref{alg:joint_opt}):
\begin{enumerate}
    \item \textbf{Synchronization Sweep}: Fix $\rho=0$ (no completion) and scan $H$. This identifies the ``safe'' region where temporal alignment gains outweigh data loss.
    \item \textbf{Completion Refinement}: Fix the candidate $H$ and increase $\rho$ via interpolation. This probes how much information can be recovered to further push the performance boundary. However, this comes with a cost: aggressive completion ($\rho \to 100\%$) introduces synthetic artifacts and distribution shifts that deviate from the true physical dynamics. Thus, $R(\rho)$ is expected to exhibit a peak, reflecting the trade-off between information recovery and interpolation noise.
\end{enumerate}

This joint mechanism ensures that TCSC achieves a performance upper bound that neither loose synchronization (poor $TC$) nor strict synchronization alone (poor $\mathcal{I}_{\mathrm{total}}$) can reach. The diagnostic metrics $\mathrm{TC}(H^*)$ and $\mathcal{I}_{\mathrm{total}}(H^*, \rho^*)$ are then used to post-hoc validate that this point indeed represents the optimal trade-off between physical alignment and information integrity.

\section{Experiments}
\label{sec:experiments}
We conduct a comprehensive evaluation to validate the proposed TCSC framework. Our experiments aim to: (1) demonstrate the superiority of TCSC over baseline synchronization strategies across diverse manipulation tasks; (2) analyze the internal trade-off between temporal consistency and information completeness; and (3) verify the generalization of our method on real-world robotic platforms.

\subsection{Datasets and Experimental Set-Up}
\label{subsec:setup}

\subsubsection{Simulation Platform and Tasks}
Simulation experiments are conducted in the \textbf{RoboTwin} physics simulator, which provides high-fidelity dynamics and configurable multimodal sensing. 

\paragraph{Sim-to-Real Temporal Modeling}
To bridge the gap between simulation and real-world asynchronous dynamics, we introduce a \textbf{stochastic message queue mechanism} that explicitly models communication delays and packet loss.
\begin{table}[htbp]
    \centering
    \caption{Sim-to-Real Disturbance Settings for Each Task. We apply task-specific jitter ($\sigma$) and dropout rates ($p$) to simulate realistic sensor degradation.}
    \label{tab:disturbance_settings}
    \begin{tabular}{lcc}
        \toprule
        \textbf{Task Name} & \textbf{Jitter $\sigma$ (ms)} & \textbf{Dropout $p$ (\%)} \\
        \midrule
        Task 1: Adjust Bottle & 25 & 15 \\
        Task 2: Beat Hammer & 20 & 10 \\
        Task 3: Rank RGB & 15 & 5 \\
        Task 4: Rank Size & 30 & 20 \\
        Task 5: Click Alarm & 35 & 25 \\
        \bottomrule
    \end{tabular}
\end{table}
\begin{itemize}
    \item \textbf{Asynchronous Sampling}: Each sensor operates at a distinct frequency ($f_{\text{img}} \approx 30$Hz, $f_{\text{joint}} \approx 100$Hz) with randomized initial phases.
    \item \textbf{Network Jitter Injection}: We inject random delays $\delta \sim \mathcal{N}(\mu, \sigma^2)$ into the message transmission queue to simulate network congestion and OS scheduling uncertainty.
    \item \textbf{Information Dropout}: To mimic real-world signal loss (e.g., camera frame drops), we introduce a stochastic dropout layer that randomly discards a subset of sensor packets with probability $p_{\text{drop}}$, forcing the policy to handle missing modalities.
\end{itemize}

Table~\ref{tab:disturbance_settings} details the specific disturbance parameters applied to each task, reflecting different levels of environmental complexity.

This setup ensures that our simulation environment faithfully reproduces the ``Temporal Sim-to-Real Mismatch'' challenges encountered on physical hardware.

We evaluate five tasks in RoboTwin, which form the standard benchmark suite for our controlled analysis:
\begin{enumerate}
    \item \textbf{Task 1: Adjust Bottle}.
    Pick up and reorient a bottle on the table using the correct arm.
    \item \textbf{Task 2: Beat Block Hammer}.
    Grasp a hammer and strike a wooden block, testing tool use and dynamic contact.
    \item \textbf{Task 3: Blocks Ranking RGB}.
    Arrange red, green, and blue blocks in a fixed left-to-right order.
    \item \textbf{Task 4: Blocks Ranking Size}.
    Rank three blocks by size (colors randomized).
    \item \textbf{Task 5: Click Alarmclock}.
    Press the alarm clock button, requiring high positioning precision.
\end{enumerate}

\subsubsection{Policy Architectures}
To evaluate the universality of our protocol, we employ three state-of-the-art policy architectures as backbones:
\begin{itemize}
    \item \textbf{ACT (Action Chunking with Transformers)} \cite{zhao2023learning}: A transformer-based policy that uses a CVAE to model multimodal distributions and predicts action chunks to handle temporal dependencies. It serves as a strong baseline for imitation learning.
    \item \textbf{$\pi_0$ and $\pi_{0.5}$} \cite{physicalintelligence2024pi0}: Recent foundation models from Physical Intelligence. $\pi_0$ is a large-scale flow-matching policy trained on diverse robotic datasets, exhibiting strong generalization. $\pi_{0.5}$ is a lightweight variant optimized for efficiency. These models represent the cutting edge of generalist robot policies.
\end{itemize}
We freeze the model architectures and only modify the data input pipeline to apply TCSC.

\rev{\textbf{Implementation Details:} All models were fine-tuned on a cluster of eight NVIDIA H200 GPUs and deployed for inference on a single NVIDIA H20 GPU (96GB VRAM). We used the AdamW optimizer with a learning rate of $1e^{-4}$ and a batch size of 256. The diffusion policy backbone was based on a U-Net architecture with 100 diffusion steps.}

\subsubsection{Evaluation Metrics}
We employ the following metrics to quantitatively evaluate performance:
\begin{itemize}
    \item \textbf{Task Success Rate ($R$)}: The primary performance metric, defined as:
    \begin{equation}
    R = \frac{1}{N} \sum_{i=1}^{N} x_i,
    \end{equation}
    where $N$ is the total number of evaluation episodes, and $x_i$ is a binary indicator variable representing the outcome of the $i$-th episode:
    \begin{equation*}
    x_i = 
    \begin{cases} 
    1, & \text{if episode } i \text{ succeeds}, \\ 
    0, & \text{otherwise}. 
    \end{cases}
    \end{equation*}
    
    \item \textbf{Temporal Consistency (TC)}: We use the TC metric (Section IV-A) to characterize the alignment quality of the synchronized datasets.
    
    \item \textbf{Information Completeness ($\mathcal{I}_{\mathrm{total}}$)}: We use $\mathcal{I}_{\mathrm{total}}$ (Section IV-A) to quantify the impact of synchronization and completion on the dataset's information volume.
\end{itemize}


\subsection{Experimental Results and Analyses}
\label{subsec:results}

 \begin{figure}[!t]
    \centering
    \includegraphics[width=0.9\linewidth]{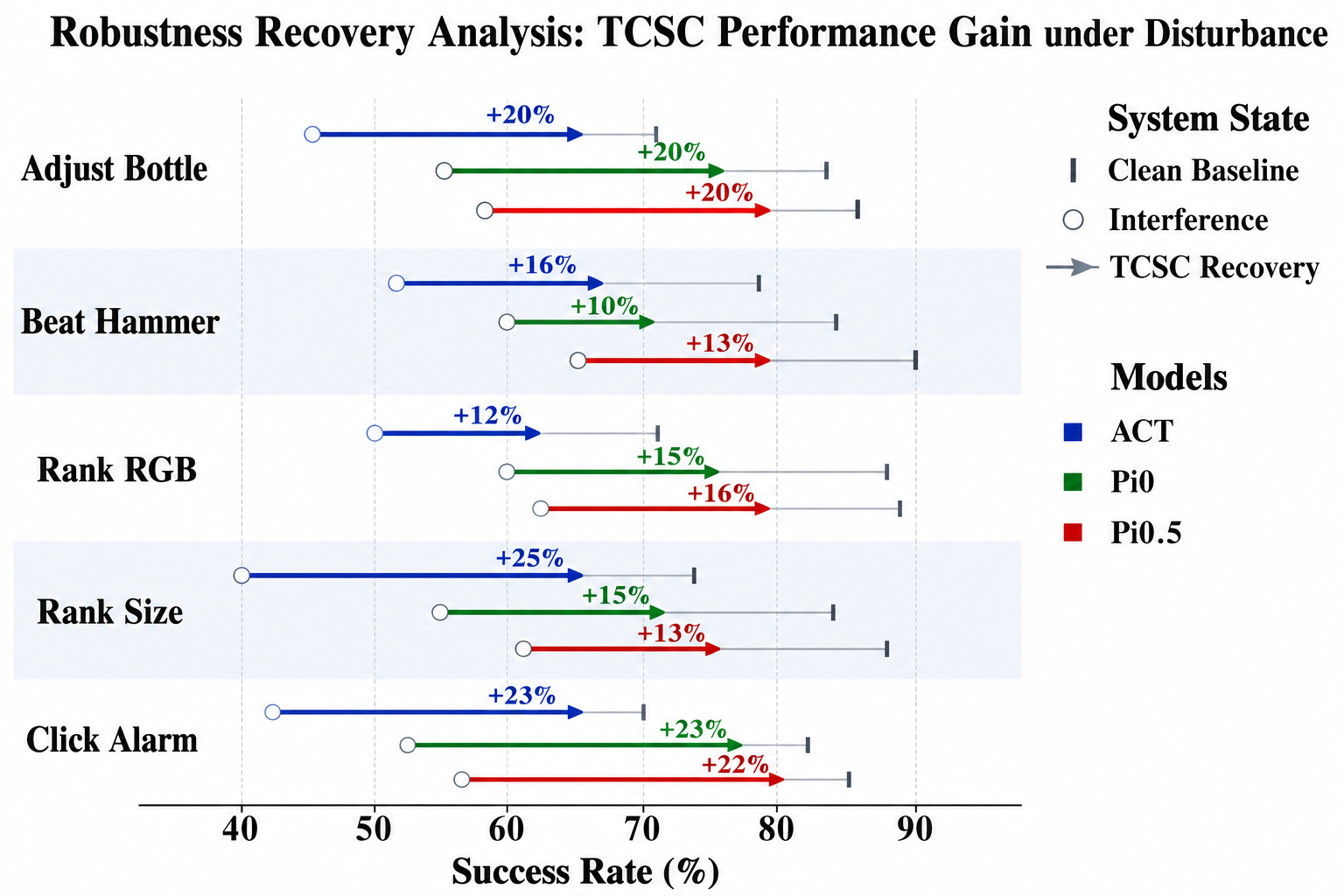}
    \caption{\rev{\textbf{Robustness Recovery Analysis.} TCSC consistently recovers performance under Sim-to-Real disturbances across three architectures (ACT, $\pi_0$, $\pi_{0.5}$).}}
    \label{fig:full_task_comp}
\end{figure}
\subsubsection{Comparison with SOTA Baselines}

\begin{table*}[t!]
    \centering
    \caption{Best hyperparameters on the validation set. We report the best history window $H^*$ and the best completion level $\rho^*$ for five simulated tasks.}
    \label{tab:optimal_params}
    \begin{tabular}{lcc}
        \toprule
        \textbf{Task Name} & \textbf{Optimal Window $H^*$ (ms)} & \textbf{Optimal Interp. $\rho^*$ (\%)} \\
        \midrule
        Task 1: Adjust Bottle & 60 & 20 \\
        Task 2: Beat Block Hammer & 50 & 15 \\
        Task 3: Blocks Ranking RGB & 40 & 10 \\
        Task 4: Blocks Ranking Size & 75 & 25 \\
        Task 5: Click Alarmclock & 85 & 35 \\
        \bottomrule
    \end{tabular}
\end{table*}

To rigorously evaluate the robustness of TCSC, we compare three experimental settings across all simulated tasks under realistic Sim-to-Real disturbances (injected jitter $\sigma=20$ms, dropout $p=10\%$):

\begin{enumerate}
    \item \textbf{Ideal Baseline (No Interference)}: The policy operates in a pristine environment. This represents the theoretical upper bound.
    \item \textbf{Asynchronous Baseline (With Interference)}: The standard policy operating under interference. Due to loose alignment, it suffers from high Temporal Consistency error ($\mathrm{TC} \gg 0$), though Information Completeness remains high ($\mathcal{I}_{\mathrm{total}} \approx \text{max}$).
    \item \textbf{TCSC (Ours)}: By enforcing strict synchronization ($H^*$), TCSC minimizes temporal error ($\mathrm{TC} \to 0$); simultaneously, offline completion restores the lost information ($\mathcal{I}_{\mathrm{total}}$ recovered). The specific optimal parameters ($H^*$ and $\rho^*$) used for each task are detailed in Table~\ref{tab:optimal_params}.
\end{enumerate}

As shown in Fig.~\ref{fig:full_task_comp}, the introduction of interference causes a sharp performance drop in the Baseline (e.g., in \textit{Task 1}, success rate drops from $\sim 90\%$ to $\sim 60\%$). However, \textbf{TCSC effectively recovers most of this lost performance} (recovering to $\sim 85\%$). This recovery is attributed to TCSC's ability to maintain an optimal balance: it achieves the low $\mathrm{TC}$ of strict synchronization without the severe $\mathcal{I}_{\mathrm{total}}$ loss typically associated with it.

\begin{figure*}[!t]
    \centering
    \includegraphics[width=0.95\linewidth]{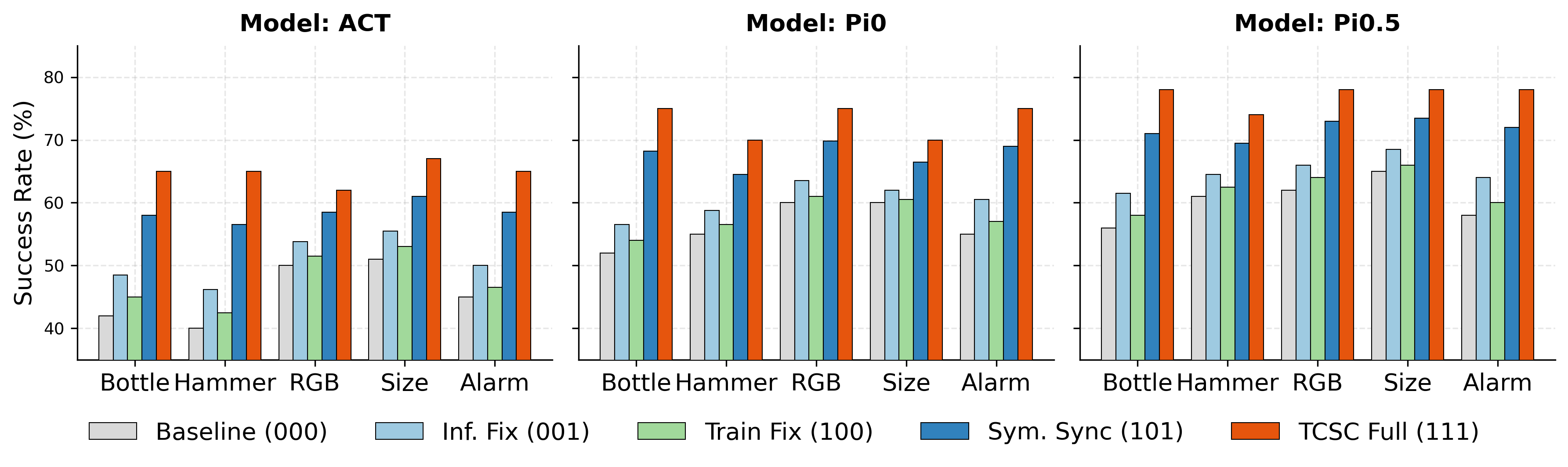}
    \caption{\rev{\textbf{Detailed Ablation Study.} Comparing five strategies across models, demonstrating that the offline completion module (TCSC Full) is essential for unlocking peak performance.}}
    \label{fig:ablation_main}
\end{figure*}

\begin{figure*}[!t]
    \centering
    \includegraphics[width=0.95\linewidth]{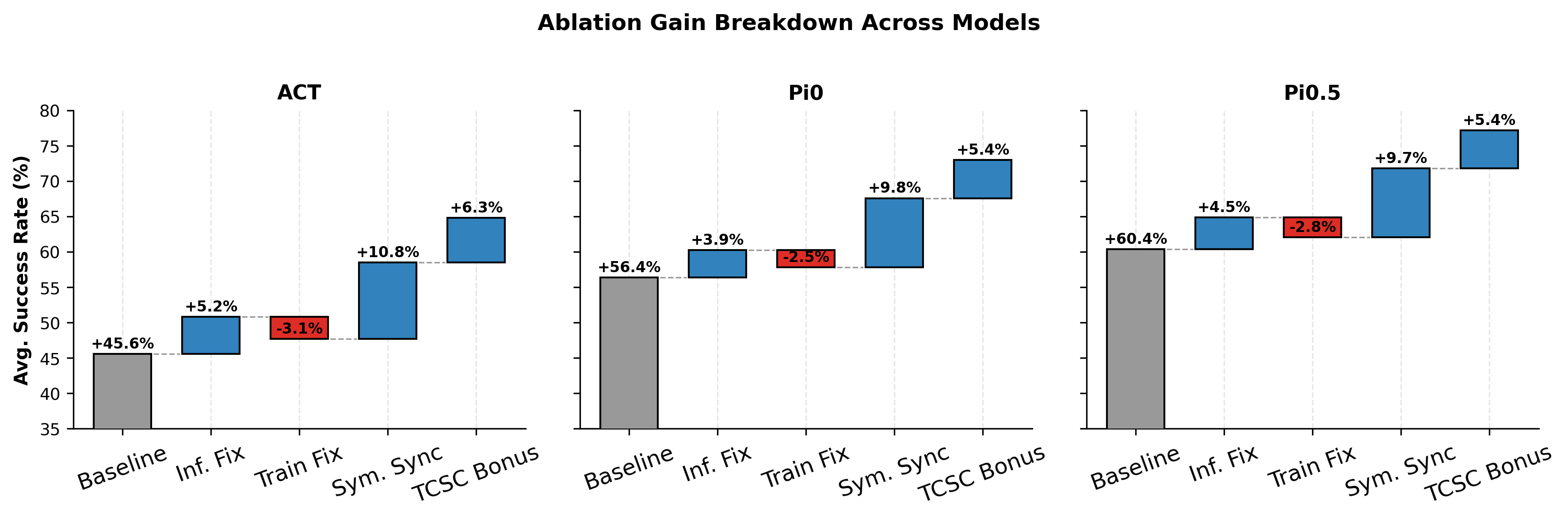}
    \caption{\rev{\textbf{Ablation Gain Breakdown.} The waterfall chart quantifies the marginal performance gain of each module. Negative gains for Training Fix (-3.1\% for ACT) indicate Train-Test Mismatch, while TCSC Full unlocks peak performance by combining Symmetric Sync with Offline Completion.}}
    \label{fig:ablation_gain}
\end{figure*}
\subsection{Ablation Study: Contribution of Core Modules}
\label{subsec:ablation}

To rigorously validate the design of TCSC, we decompose our method into its core components and analyze their individual and combined contributions. Specifically, we investigate the necessity of the ``Asymmetric Strategy'' (Training with completion, Inference without) by comparing five distinct configurations along the evolution path from the baseline to TCSC.

\subsubsection{Experimental Configurations}
We define the configurations based on three binary factors $(s_{train}, s_{inf}, c_{train})$: \textit{Training Sync} ($s_{train}$), \textit{Inference Sync} ($s_{inf}$), and \textit{Training Completion} ($c_{train}$).
\begin{enumerate}
    \item \textbf{Baseline (000)}: No synchronization or completion ($s_{\mathrm{train}}=0, s_{\mathrm{inf}}=0, c_{\mathrm{train}}=0$).
    \item \textbf{Inf. Fix (010)}: Synchronization only at inference ($s_{\mathrm{train}}=0, s_{\mathrm{inf}}=1, c_{\mathrm{train}}=0$).
    \item \textbf{Train Fix (100)}: Synchronization only at training ($s_{\mathrm{train}}=1, s_{\mathrm{inf}}=0, c_{\mathrm{train}}=0$).
    \item \textbf{Sym. Sync (110)}: Strict synchronization at both stages ($s_{\mathrm{train}}=1, s_{\mathrm{inf}}=1, c_{\mathrm{train}}=0$).
    \item \textbf{TCSC Full (111)}: Strict synchronization at both stages plus offline completion during training ($s_{\mathrm{train}}=1, s_{\mathrm{inf}}=1, c_{\mathrm{train}}=1$).
\end{enumerate}

\subsubsection{Results and Analysis}
Fig.~\ref{fig:ablation_main} presents the detailed performance across all tasks and models, while Fig.~\ref{fig:ablation_gain} visualizes the average marginal gain of each step.

\paragraph{1. Inference-Only Fix yields limited gains}
Applying synchronization only at inference (\textit{Inf. Fix}) improves success rates by an average of $\sim 4-5\%$ compared to the Baseline. While this reduces temporal error during execution, the policy remains suboptimal because it was trained on ``dirty'' (asynchronous) data, leading to a distribution shift.

\paragraph{2. Training-Only Fix is detrimental (The Mismatch Effect)}
Crucially, applying synchronization only during training (\textit{Train Fix}) often leads to \textbf{performance degradation} (e.g., $-3.1\%$ for ACT, $-2.5\%$ for $\pi_0$, as shown in Fig.~\ref{fig:ablation_gain}). Although the training data is clean, the policy is fed asynchronous, noisy inputs during inference. This \textbf{Train-Test Mismatch} confuses the policy, proving that ``better training data'' alone is insufficient if the inference pipeline does not match.

\paragraph{3. Symmetric Synchronization restores consistency}
When synchronization is applied at both stages (\textit{Sym. Sync}), we observe a substantial performance jump (e.g., $+10.8\%$ for ACT). This confirms that \textbf{End-to-End Consistency} is critical: the policy must infer under the same temporal constraints it was trained on.

\paragraph{4. Offline Completion unlocks peak performance}
Finally, TCSC (\textit{TCSC Full}) adds offline interpolation to the training phase. This step contributes an additional $\sim 5-6\%$ gain, pushing the success rate to its peak. By recovering the information lost due to strict windowing (as defined by $\mathcal{I}_{\mathrm{total}}$), TCSC allows the policy to learn from both ``temporally aligned'' and ``information-rich'' data, achieving the best of both worlds.

\begin{figure*}[!t]
    \centering
    \subfloat[Success Rate vs. Temporal Cost (TC)\label{fig:h_tc}]{\includegraphics[width=0.48\linewidth]{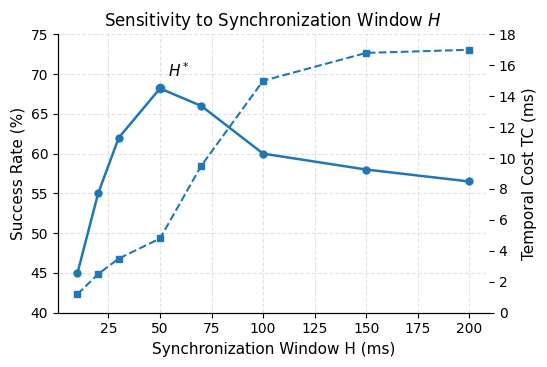}}
    \hfill
    \subfloat[Success Rate vs. Information Total ($\mathcal{I}_{\mathrm{total}}$)\label{fig:h_info}]{\includegraphics[width=0.48\linewidth]{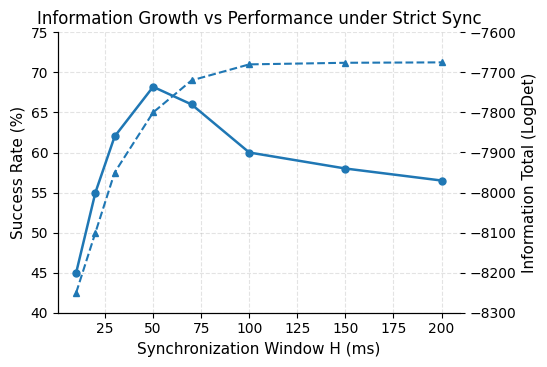}}
    \caption{\textbf{Sensitivity to Synchronization Window $H$.} (a) As $H$ increases, Temporal Cost (TC, dashed line) rises, leading to a performance drop in the large-$H$ regime. (b) As $H$ decreases, Information Total (dashed line) collapses, causing failure in the small-$H$ regime. $H^*$ strikes the optimal balance.}
    \label{fig:h_analysis}
\end{figure*}
\subsection{Mechanism Analysis: The Time-Information Trade-off}
\label{subsec:mechanism}

While the previous section established \textit{that} TCSC works, this section investigates \textit{why} it works. We posit that the optimal performance arises from navigating a fundamental trade-off between \textbf{Temporal Consistency (TC)} and \textbf{Information Completeness ($\mathcal{I}_{\mathrm{total}}$)}. Using \textit{Task 1: Adjust Bottle} as a representative case study, we analyze the sensitivity of the policy to the two key hyperparameters: synchronization window $H$ and completion ratio $\rho$.

\subsubsection{Sensitivity to Synchronization Window (\texorpdfstring{$H$}{H})}

Fig.~\ref{fig:h_analysis} illustrates the dual impact of the history window $H$ on success rate and theoretical metrics. \rev{This analysis directly addresses the impact of synchronization strictness on task performance, comparing our dynamic window approach against fixed-window baselines.}
\begin{itemize}
    \item \textbf{The ``Strictness Penalty'' (Left Regime, $H < 30$ms)}: As shown in Fig.~\ref{fig:h_analysis}(b), tightening $H$ causes $\mathcal{I}_{\mathrm{total}}$ (dashed line) to drop precipitously due to data scarcity. Although this minimizes temporal cost (Fig.~\ref{fig:h_analysis}(a), dashed line), the collapse in information volume leaves the policy with insufficient state representation, leading to poor success rates.
    \item \textbf{The ``Looseness Penalty'' (Right Regime, $H > 100$ms)}: Conversely, relaxing $H$ saturates information growth (Fig.~\ref{fig:h_analysis}(b)) but significantly increases temporal cost (Fig.~\ref{fig:h_analysis}(a)). The policy is misled by causally inconsistent signals, resulting in a gradual performance decline.
    \item \textbf{The Sweet Spot ($H^*$)}: The peak performance at $H^* \approx 50$ms represents the optimal compromise, where the system minimizes temporal error without sacrificing critical information volume.
\end{itemize}

\subsubsection{Sensitivity to Completion Ratio (\texorpdfstring{$\rho$}{rho})}

\begin{figure}[htbp]
    \centering
    \includegraphics[width=1\linewidth]{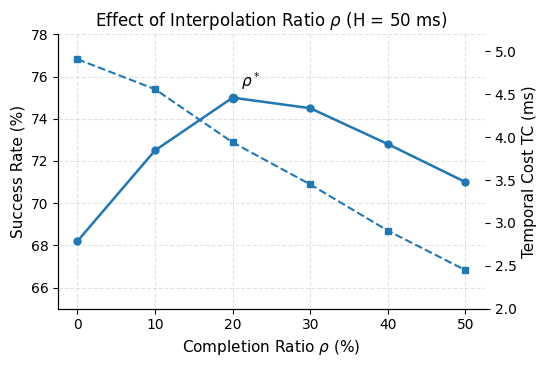}
    \caption{\textbf{Effect of Completion Ratio $\rho$ on Performance and TC.} While increasing $\rho$ monotonically reduces Temporal Cost (dashed line), the Success Rate (solid line) peaks at $\rho \approx 20\%$. The subsequent drop suggests that excessive interpolation introduces harmful artifacts that compromise physical fidelity. \rev{Note that $\rho=0$ corresponds to the baseline "Simple Timestamp Alignment" strategy (no completion), while TCSC ($\rho \approx 20\%$) significantly outperforms this conventional SOTA baseline by restoring information integrity.}}
    \label{fig:rho_analysis}
\end{figure}

Given the optimal window $H^*$, we examine the impact of offline completion. Fig.~\ref{fig:rho_analysis} reveals an inverted-U relationship between completion ratio $\rho$ and success rate.
\begin{itemize}
    \item \textbf{Comparison with Simple Timestamp Alignment ($\rho=0$)}: \rev{The case where $\rho=0$ represents the standard "Simple Timestamp Alignment" strategy, which strictly aligns timestamps but discards any missing data. As shown in Fig.~\ref{fig:rho_analysis}, TCSC ($\rho > 0$) consistently achieves higher success rates than this baseline, demonstrating that recovering missing information via completion is crucial for robustness.}
    \item \textbf{Information Recovery (Ascending Phase, $\rho < 30\%$)}: Increasing $\rho$ effectively restores missing information, boosting success rates. Interestingly, we also observe a monotonic decrease in Temporal Cost (TC, dashed line). This is a ``mathematical bonus'': since interpolated samples have zero temporal error by definition, adding them lowers the average TC of the dataset.
    \item \textbf{Diminishing Returns and Artifacts (Descending Phase, $\rho > 40\%$)}: Beyond the optimal point, success rate begins to decline despite the continued improvement in TC. This divergence indicates that the \textbf{``Smoothing Artifact''} becomes dominant: simple interpolation fails to capture high-frequency physical dynamics (e.g., impact forces). Excessive completion introduces a distribution shift that outweighs the benefits of lower TC and higher information volume.
\end{itemize}

\subsection{Real-World Verification}
\label{subsec:real_world}

To validate the generalization of our findings, we deployed TCSC on two physical robot platforms: \textbf{Cobot Magic} and \textbf{FR3 (Franka Research 3)}.

\subsubsection{Experimental Setup and Task Design}

We adopt a unified perception scheme: Intel RealSense D435 cameras provide visual input (RGB only), while robot joint angles serve as proprioceptive input. Control commands are absolute joint angles.
\begin{itemize}
    \item \textbf{Platform A: Cobot Magic (Dual-Arm Manipulation)}.
    This humanoid platform consists of dual 6-DoF arms and two-finger grippers.
    \rev{\textbf{Task 6: Domestic Object Tidy-up}: The robot must pick up soft objects (e.g., scattered cloth) and place them into a specific storage box. This task simulates a typical smart home assistant organizing cluttered household items, challenging the dynamic planning using low-cost, asynchronous consumer sensors.}
    \item \textbf{Platform B: Franka Emika FR3 (High-Precision Assembly)}.
    This platform features a 7-DoF high-precision torque-controlled arm with a two-finger gripper.
    \rev{\textbf{Task 7: Consumer Electronics Assembly/Maintenance} : In this task, the robot must precisely insert a rigid metal slider into a vise. While implemented using standard laboratory hardware, this tight-tolerance rigid-body insertion serves as a strict physical proxy for the mechanical challenges encountered in consumer electronics maintenance and smart home DIY setups. For instance, it mimics the precision required for a home assistant robot to insert a tight-fitting smart module (e.g., a removable battery) into a docking station. Such tasks demand extremely high positional accuracy, where any trajectory deviation caused by temporal sensor misalignment can lead to mechanical jamming.}
\end{itemize}

\subsubsection{Evaluation Protocol}
\begin{itemize}
    \item \textbf{Criteria}: For \textit{Domestic Object Tidy-up}, success is defined as the object landing completely inside the box without popping out. For \textit{Consumer Electronics Assembly}, success is defined as the slider sliding fully into the vise bottom without mechanical jamming.
    \item \textbf{Procedure}: We compare two strategies: \textbf{Base (Asynchronous)} vs. \textbf{TCSC}. Each strategy undergoes \textbf{100 independent trials} (divided into 5 sessions of 20 continuous trials to eliminate randomness). Before each attempt, the environment is manually reset with objects randomly placed within a specified region, strictly ensuring consistent initial distributions between training and inference.
\end{itemize}
\subsubsection{Results and Analysis}
\begin{figure}[t]
    \centering
    \setlength{\abovecaptionskip}{2pt}
    \setlength{\belowcaptionskip}{-5pt}
    \includegraphics[width=0.95\linewidth]{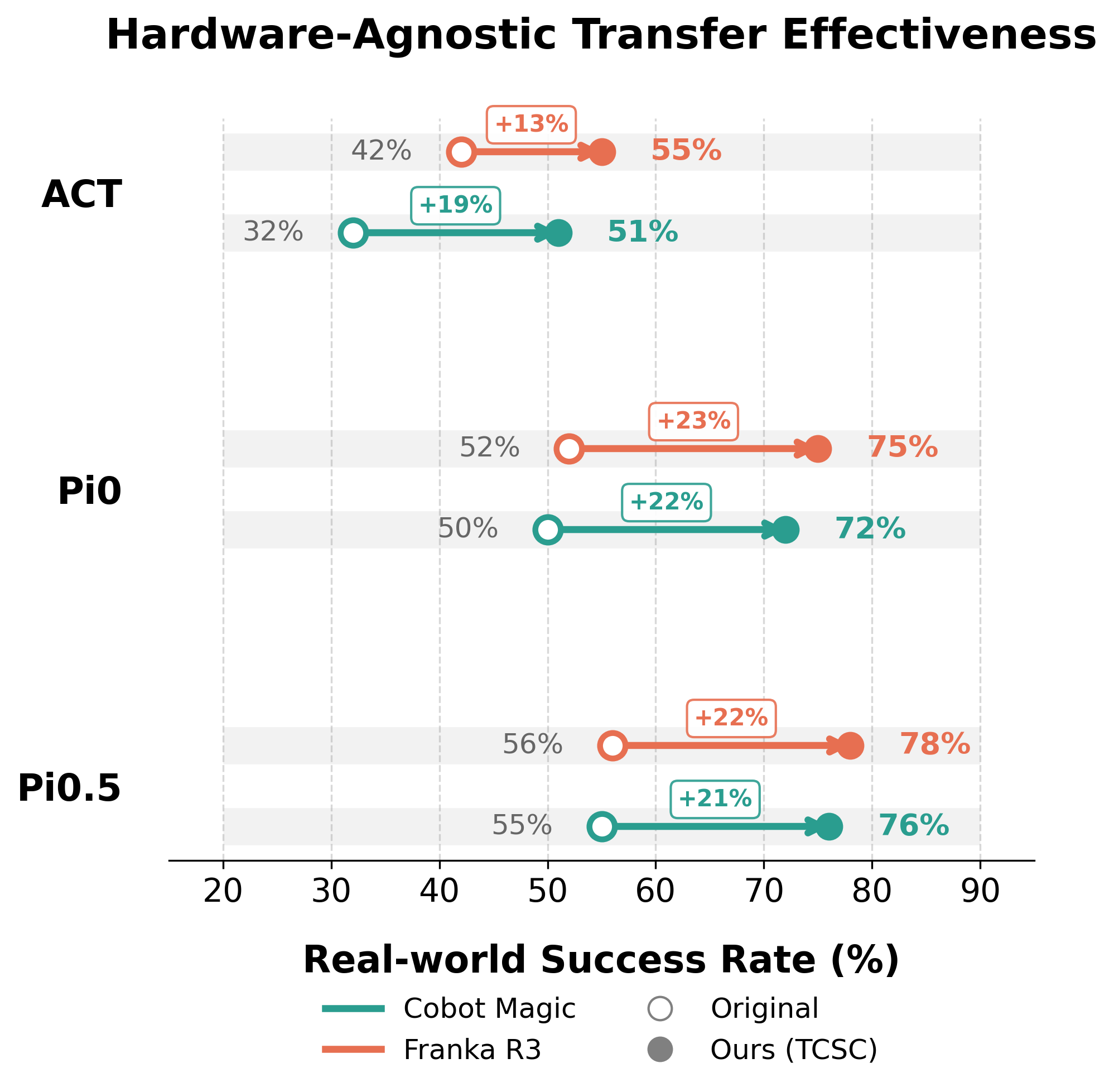}
    \caption{\textbf{Hardware-Agnostic Transfer Effectiveness.} We evaluate the transfer performance of TCSC on two real-world platforms (Cobot Magic and Franka FR3) using three different policy backbones (ACT, $\pi_0$, $\pi_{0.5}$). TCSC (solid arrows) consistently achieves significant performance gains (+13\% to +23\%) over the asynchronous baseline (hollow circles), validating its robustness across diverse hardware and model architectures.}
    \label{fig:real_sr}
\end{figure}
The real-world success rates are summarized in Fig.~\ref{fig:real_sr}.
\begin{itemize}
    \item On \textbf{Cobot Magic (Domestic Object Tidy-up)}, TCSC improved the success rate across different backbone policies. For instance, with the $\pi_0$ backbone, the success rate increased from \textbf{50\% to 72\%} (+22\%). The Base strategy often suffered from missed grasps or collisions due to lagged visual feedback.
    \item On \textbf{Franka FR3 (Consumer Electronics Assembly)}, TCSC demonstrated robust gains. With the $\pi_0$ backbone, the success rate jumped from \textbf{52\% to 75\%} (+23\%). TCSC effectively mitigated end-effector jitter caused by temporal desynchronization, resulting in smoother insertion.
\end{itemize}
These results confirm that the ``Time-Information Trade-off'' identified in simulation is a fundamental characteristic of embodied systems, and TCSC's optimized parameters ($H^*, \rho^*$) transfer effectively to physical hardware, consistently outperforming baselines across heterogeneous platforms and model architectures (ACT, $\pi_0$, $\pi_{0.5}$).

\subsection{Computational Complexity Analysis}
\rev{A key concern for real-time deployment is the computational overhead of TCSC. We clarify that TCSC introduces negligible latency during online inference.}

\rev{\begin{itemize}
    \item \textbf{Online Inference ($O(1)$)}: The strict synchronization is implemented via a ring buffer. Checking if the latest observation satisfies the Wasserstein constraint $\epsilon^*$ is a constant-time lookup operation. No heavy computation (like interpolation) occurs online.
    \item \textbf{Offline Training}: The computationally expensive components, RAFT (optical flow) and Spline interpolation, are performed entirely offline during the data preprocessing phase. This increases training preparation time but has zero impact on the control loop frequency (typically 50Hz-100Hz).
    \item \textbf{Search Cost}: The two-stage parameter search (Algorithm \ref{alg:joint_opt}) is a one-time offline process. While it requires training multiple policy variants (typically 5-8 runs), this cost is amortized over the entire deployment lifecycle.
\end{itemize}
Thus, TCSC is suitable for resource-constrained edge platforms, as verified on our local Cobot control PC (Intel i7 CPU, no GPU for control logic).}

\subsection{Limitations and Failure Modes}
\rev{While robust, TCSC has boundaries. 
\begin{itemize}
    \item \textbf{High Dropout Regimes ($p > 50\%$)}: If the sensor loss rate exceeds 50\%, the interpolation module may generate ``hallucinated'' trajectories that deviate from physics, potentially misleading the policy.
    \item \textbf{Non-Smooth Dynamics}: The cubic spline assumption implies smooth motion. In tasks with hard impacts (e.g., hammering), the smoothing effect might filter out high-frequency force spikes, although visual feedback often compensates for this loss.
\end{itemize}}

\section{Conclusion}
\label{sec:conclusion}
In this work, we address the critical challenge of temporal misalignment in multimodal embodied intelligence, identifying ``Temporal Sim-to-Real Mismatch'' as a primary bottleneck for Sim-to-Real transfer. We introduce TCSC, a unified protocol that harmonizes inference-time strict synchronization with training-time spatiotemporal completion. By formalizing the trade-off between Temporal Consistency (TC) and Information Completeness ($\mathcal{I}_{\mathrm{total}}$), we demonstrate that an optimal ``sweet spot'' exists where policy robustness is maximized. 
\rev{Extensive experiments confirm that TCSC recovers performance under heterogeneous sampling rates and network jitter. As shown in Fig.~\ref{fig:ablation_main}, the synergy between strict synchronization and information completion (TCSC Full) provides the highest marginal gain. Furthermore, the successful deployment on two distinct physical platforms (Cobot Magic and Franka FR3) and three diverse policy architectures (ACT, $\pi_0$, $\pi_{0.5}$) serves as evidence of the method's generalizability across hardware and software stacks.}
\rev{Our findings suggest that explicitly modeling and compensating for the ``age of information'' is essential for deploying reliable embodied agents on affordable consumer electronics. This framework paves the way for the widespread adoption of intelligent domestic assistants in smart home ecosystems.} \rev{Future work will explore adaptive synchronization windows that dynamically adjust $H_t$ based on real-time network jitter estimation $\hat{\sigma}_t$ (e.g., via Kalman Filtering), enabling the system to balance robustness and responsiveness in varying network conditions.}

\section*{ACKNOWLEDGMENT}
In accordance with the IEEE guidelines regarding the use of Generative AI, the authors acknowledge the use of Generative AI for language editing and text refinement. The AI was used strictly as a proofreading tool to polish the authors' original drafts and remove the backgrounds of certain elements in the figures. All technical content, ideas, data, code, and figures are solely the original work of human authors.

\bibliographystyle{IEEEtran}
\bibliography{references}

@article{Levine2016JMLR,
  author       = {Sergey Levine and Chelsea Finn and Trevor Darrell and Pieter Abbeel},
  title        = {End-to-End Training of Deep Visuomotor Policies},
  journal      = {Journal of Machine Learning Research},
  volume       = {17},
  number       = {39},
  pages        = {1--40},
  year         = {2016}
}

@article{Wang2024TITS,
  author       = {Xuan Wang and Kaiqiang Li and Abdellah Chehri},
  title        = {Multi-Sensor Fusion Technology for 3D Object Detection in Autonomous Driving: A Review},
  journal      = {IEEE Transactions on Intelligent Transportation Systems},
  volume       = {25},
  number       = {2},
  pages        = {1148--1165},
  year         = {2024},
  doi          = {10.1109/TITS.2023.3317372}
}

@article{Gallego2022TPAMI,
  author       = {Guillermo Gallego and Tobi Delbruck and Garrick Orchard and Chiara Bartolozzi and Brian Taba and Andrea Censi and Stefan Leutenegger and Andrew J. Davison and Jorg Conradt and Kostas Daniilidis and Davide Scaramuzza},
  title        = {Event-Based Vision: A Survey},
  journal      = {IEEE Transactions on Pattern Analysis and Machine Intelligence},
  volume       = {44},
  number       = {1},
  pages        = {154--180},
  year         = {2022},
  doi          = {10.1109/TPAMI.2020.3008413}
}

@article{Liu2023TIP,
  author       = {Chengxu Liu and Huan Yang and Jianlong Fu and Xueming Qian},
  title        = {TTVFI: Learning Trajectory-Aware Transformer for Video Frame Interpolation},
  journal      = {IEEE Transactions on Image Processing},
  volume       = {32},
  pages        = {4728--4741},
  year         = {2023},
  doi          = {10.1109/TIP.2023.3302990}
}

@article{Feng2021TITS,
  author       = {Di Feng and Christian Haase-Sch{\"u}tz and Lars Rosenbaum and Heinz Hertlein and Fabian Timm and Claudius Gl{\"a}ser and Werner Wiesbeck and Klaus Dietmayer},
  title        = {Deep Multi-Modal Object Detection and Semantic Segmentation for Autonomous Driving: Datasets, Methods, and Challenges},
  journal      = {IEEE Transactions on Intelligent Transportation Systems},
  volume       = {22},
  number       = {3},
  pages        = {1341--1360},
  year         = {2021},
  doi          = {10.1109/TITS.2020.2972974}
}

@article{Yao2024TIV,
  author       = {Shanliang Yao and Runwei Guan and Xiaoyu Huang and Zhuoxiao Li and Xiangyu Sha and Yong Yue and Eng Gee Lim and Hyungjoon Seo and Ka Lok Man and Xiaohui Zhu and Yutao Yue},
  title        = {Radar-Camera Fusion for Object Detection and Semantic Segmentation in Autonomous Driving: A Comprehensive Review},
  journal      = {IEEE Transactions on Intelligent Vehicles},
  volume       = {9},
  number       = {1},
  pages        = {2094--2128},
  year         = {2024},
  doi          = {10.1109/TIV.2023.3307157}
}

@article{Mao2023IJCV,
  author       = {J. Mao and S. Shi and X. Wang and H. Li},
  title        = {3D Object Detection for Autonomous Driving: A Comprehensive Survey},
  journal      = {International Journal of Computer Vision},
  year         = {2023},
  doi          = {10.1007/s11263-023-01784-z}
}

@article{Shen2021TIP,
  author       = {Wenbo Shen and Wenxiu Bao and Guangtao Zhai and Li Chen and Xin Min and Zhiyong Gao},
  title        = {Video Frame Interpolation and Enhancement via Pyramid Recurrent Framework},
  journal      = {IEEE Transactions on Image Processing},
  volume       = {30},
  pages        = {277--292},
  year         = {2021},
  doi          = {10.1109/TIP.2020.3023431}
}

@article{Bao2021TPAMI,
  author       = {Wenbo Bao and Wei{-}Sheng Lai and Xiaosheng Zhang and Zhiyong Gao and Ming{-}Hsuan Yang},
  title        = {MEMC-Net: Motion Estimation and Motion Compensation Driven Neural Network for Video Interpolation and Enhancement},
  journal      = {IEEE Transactions on Pattern Analysis and Machine Intelligence},
  volume       = {43},
  number       = {3},
  pages        = {933--948},
  year         = {2021},
  doi          = {10.1109/TPAMI.2019.2947032}
}

@article{Yuan2024JSAC,
  author       = {Wei Yuan and Zhen Yang and Lei Chen and Rong Zhang and Yong Yao and Yifan Cui and Yuan Zhang and H. Vincent Poor},
  title        = {Wireless Localization and Formation Control With Asynchronous Agents},
  journal      = {IEEE Journal on Selected Areas in Communications},
  volume       = {42},
  number       = {10},
  pages        = {2890--2904},
  year         = {2024},
  doi          = {10.1109/JSAC.2024.3414616}
}

@article{Bigun1991PAMI,
  author       = {Josef Bigun and G{\"o}sta H. Granlund and Johan Wiklund},
  title        = {Multidimensional Orientation Estimation with Applications to Texture Analysis and Optical Flow},
  journal      = {IEEE Transactions on Pattern Analysis and Machine Intelligence},
  volume       = {13},
  number       = {8},
  month        = {Aug.},
  pages        = {775--790},
  year         = {1991}
}

@article{Lenz2015IJRR,
  author       = {Ian Lenz and Honglak Lee and Ashutosh Saxena},
  title        = {Deep Learning for Detecting Robotic Grasps},
  journal      = {The International Journal of Robotics Research},
  volume       = {34},
  number       = {4-5},
  pages        = {705--724},
  year         = {2015}
}

@inproceedings{Niklaus2017ICCV,
  author       = {Simon Niklaus and Long Mai and Feng Liu},
  title        = {Video Frame Interpolation via Adaptive Separable Convolution},
  booktitle    = {IEEE International Conference on Computer Vision (ICCV)},
  year         = {2017}
}

@inproceedings{Jiang2018CVPR,
  author       = {Huaizu Jiang and Deqing Sun and Varun Jampani and Ming-Hsuan Yang and Erik Learned-Miller and Jan Kautz},
  title        = {Super SloMo: High Quality Estimation of Multiple Intermediate Frames for Video Interpolation},
  booktitle    = {IEEE Conference on Computer Vision and Pattern Recognition (CVPR)},
  year         = {2018}
}

@book{BarShalom2001Book,
  author       = {Yaakov Bar-Shalom and X. Rong Li and Thiagalingam Kirubarajan},
  title        = {Estimation with Applications to Tracking and Navigation},
  publisher    = {Wiley},
  year         = {2001}
}

@article{Chitta2023TPAMI,
  author       = {Kashyap Chitta and Aditya Prakash and Bernhard Jaeger and Zehao Yu and Katrin Renz and Andreas Geiger},
  title        = {TransFuser: Imitation With Transformer-Based Sensor Fusion for Autonomous Driving},
  journal      = {IEEE Transactions on Pattern Analysis and Machine Intelligence},
  volume       = {45},
  number       = {11},
  pages        = {12878--12895},
  year         = {2023},
  doi          = {10.1109/TPAMI.2022.3200245}
}

@article{Huan2024TVT,
  author       = {Xintao Huan and Wen Chen and Tianli Wang and Han Hu},
  title        = {A Microsecond Energy-Efficient LoRa Time Synchronization Based on Low-Layer Timestamping and Asymmetric Time Translation},
  journal      = {IEEE Transactions on Vehicular Technology},
  volume       = {73},
  number       = {5},
  pages        = {7328--7332},
  year         = {2024},
  doi          = {10.1109/TVT.2023.3339169}
}

@article{Cui2022TITS,
  author       = {Yaodong Cui and Ren Chen and Wenbo Chu and Liang Chen and Ding Tian and Yuxuan Li and Dongpu Cao},
  title        = {Deep Learning for Image and Point Cloud Fusion in Autonomous Driving: A Review},
  journal      = {IEEE Transactions on Intelligent Transportation Systems},
  volume       = {23},
  number       = {2},
  pages        = {722--739},
  year         = {2022},
  doi          = {10.1109/TITS.2020.3023541}
}

@article{Arnold2022TITS,
  author       = {Eduardo Arnold and Mehrdad Dianati and Robert de Temple and Saber Fallah},
  title        = {Cooperative Perception for 3D Object Detection in Driving Scenarios Using Infrastructure Sensors},
  journal      = {IEEE Transactions on Intelligent Transportation Systems},
  volume       = {23},
  number       = {3},
  pages        = {1852--1864},
  year         = {2022},
  doi          = {10.1109/TITS.2020.3028424}
}

@article{Roriz2022TITS,
  author       = {Ricardo Roriz and Jorge Cabral and Tiago Gomes},
  title        = {Automotive LiDAR Technology: A Survey},
  journal      = {IEEE Transactions on Intelligent Transportation Systems},
  volume       = {23},
  number       = {7},
  pages        = {6282--6297},
  year         = {2022},
  doi          = {10.1109/TITS.2021.3086804}
}

@inproceedings{zhao2023learning,
  title={Learning Fine-Grained Bimanual Manipulation with Low-Cost Hardware},
  author={Zhao, Tony Z. and Kumar, Vikash and Levine, Sergey and Finn, Chelsea},
  booktitle={Robotics: Science and Systems (RSS)},
  pages={1--16},
  year={2023}
}

@inproceedings{Park2025CVPR,
  author    = {Konyul Park and Yecheol Kim and Daehun Kim and Jun Won Choi},
  title     = {Resilient Sensor Fusion Under Adverse Sensor Failures via Multi-Modal Expert Fusion},
  booktitle = {Proceedings of the IEEE/CVF Conference on Computer Vision and Pattern Recognition (CVPR)},
  year      = {2025},
  pages     = {6720--6729}
}

@article{physicalintelligence2024pi0,
  title={$\pi_0$: A Generalist Robot Policy},
  author={{Physical Intelligence} and Bousmalis, Konstantinos and Irpan, Alex and Jang, Eric and Levine, Sergey and others},
  journal={arXiv preprint arXiv:2410.24164},
  year={2024}
}

@inproceedings{chi2023diffusion,
  title={Diffusion Policy: Visuomotor Policy Learning via Action Diffusion},
  author={Chi, Cheng and Feng, Siyuan and Du, Yilun and Xu, Zhenjia and Cousineau, Eric and Burchfiel, Benjamin and Song, Shuran},
  booktitle={Robotics: Science and Systems (RSS)},
  pages={1--16},
  year={2023}
}

@inproceedings{liu2023bevfusion,
  title={BEVFusion: Multi-Task Multi-Sensor Fusion with Unified Bird's-Eye View Representation},
  author={Liu, Zhijian and Tang, Haotian and Amini, Alexander and Yang, Xinyu and Mao, Huizi and Rus, Daniela and Han, Song},
  booktitle={IEEE International Conference on Robotics and Automation (ICRA)},
  year={2023},
  pages={2774--2781}
}

@inproceedings{rt2_2023,
  title={RT-2: Vision-Language-Action Models Transfer Web Knowledge to Robotic Control},
  author={Brohan, Anthony and Brown, Noah and Carbajal, Justice and Chebotar, Yevgen and Chen, Xi and Choromanski, Krzysztof and Ding, Tianli and Driess, Danny and Dubey, Avinava and others},
  booktitle={Conference on Robot Learning (CoRL)},
  pages={2165--2183},
  year={2023}
}

@inproceedings{Hu2023CVPR,
  title={Planning-oriented Autonomous Driving},
  author={Hu, Yihan and Yang, Jiazhi and Chen, Li and Li, Keyu and Sima, Chonghao and Zhu, Xizhou and Chai, Siqi and Du, Senyao and Lin, Tianwei and Wang, Wenhai and Lu, Lewei and Wang, Xiaogang and Dai, Jifeng and Qiao, Yu and Li, Hongyang},
  booktitle={Proceedings of the IEEE/CVF Conference on Computer Vision and Pattern Recognition (CVPR)},
  pages={17853--17862},
  year={2023}
}

@inproceedings{Lin2023ICCV,
  title={Sparse4D v2: Recurrent Temporal Fusion with Sparse Model},
  author={Lin, Xu and Lin, Tianwei and Pei, Ziyang and Huang, Licheng and Su, Zhizhong},
  booktitle={Proceedings of the IEEE/CVF International Conference on Computer Vision (ICCV)},
  pages={8723--8732},
  year={2023}
}

@inproceedings{Chebotar2023CoRL,
  title={Q-Transformer: Scalable Offline Reinforcement Learning via Autoregressive Q-Functions},
  author={Chebotar, Yevgen and Li, Albert and Hausman, Karol and Xia, Fei and Lu, Yao and Irpan, Alex and Xiao, Ted and Ibarz, Julian and Jang, Eric and Ichter, Brian and others},
  booktitle={Proceedings of the 7th Conference on Robot Learning (CoRL)},
  pages={3909--3928},
  year={2023}
}

@inproceedings{Octo2024RSS,
  title={Octo: An Open-Source Generalist Robot Policy},
  author={{Octo Model Team} and Ghosh, Dibya and Walke, Homer and Pertsch, Karl and Black, Kevin and Mees, Oier and Dasari, Sudeep and Hejna, Joey and Xu, Charles and Luo, Jianlan and Kreiman, Tobias and others},
  booktitle={Proceedings of Robotics: Science and Systems (RSS)},
  pages={1--20},
  year={2024}
}

@inproceedings{OpenX2024ICRA,
  title={Open X-Embodiment: Robot Learning Datasets and RT-X Models},
  author={{Open X-Embodiment Collaboration} and Padalkar, Abhishek and Pooley, Acorn and Jain, Ajinkya and Bewley, Alex and Herzog, Alex and Irpan, Alex and Khazatsky, Alexander and Rai, Anikait and Singh, Anikait and others},
  booktitle={IEEE International Conference on Robotics and Automation (ICRA)},
  pages={13151--13162},
  year={2024}
}

@inproceedings{Yan2023CVPR,
  title={Cross Modal Transformer: Towards Fast and Robust 3D Object Detection},
  author={Yan, Junjie and Liu, Yingfei and Wang, Tiancai and Zhang, Xiangyu and Sun, Jian},
  booktitle={Proceedings of the IEEE/CVF Conference on Computer Vision and Pattern Recognition (CVPR)},
  pages={18268--18278},
  year={2023}
}

@inproceedings{Yang2022NeurIPS,
  title={DeepInteraction: 3D Object Detection via Multi-Modal Interaction Network},
  author={Yang, Zeyu and Chen, Jiaqi and Miao, Zhenwei and Li, Wei and Zhu, Xiatian and Zhang, Li},
  booktitle={Advances in Neural Information Processing Systems (NeurIPS)},
  volume={35},
  pages={1992--2005},
  year={2022}
}

@inproceedings{Jiang2023ICCV,
  title={VAD: Vectorized Scene Representation for Efficient Autonomous Driving},
  author={Jiang, Bo and Chen, Shaoyu and Xu, Qing and Liao, Bencheng and Chen, Jiajie and Zhou, Helong and Zhang, Qian and Liu, Wenyu and Huang, Chang and Wang, Xinggang},
  booktitle={Proceedings of the IEEE/CVF International Conference on Computer Vision (ICCV)},
  pages={8340--8350},
  year={2023}
}

@inproceedings{Jiao2024CVPR,
  title={MSMDFusion: Fusing LiDAR and Camera at Multiple Scales with Multi-Depth Seeds for 3D Object Detection},
  author={Jiao, Yang and Jie, Zequn and Chen, Shaoxiang and Chen, Jingjing and Ma, Lin and Jiang, Yu-Gang},
  booktitle={Proceedings of the IEEE/CVF Conference on Computer Vision and Pattern Recognition (CVPR)},
  pages={14622--14631},
  year={2024}
}

@inproceedings{Kim2024OpenVLA,
  author       = {Kim, Moo Jin and Pertsch, Karl and Karamcheti, Siddharth and Xiao, Ted and Balakrishna, Ashwin and Nair, Suraj and Rafailov, Rafael and Foster, Ethan and Lam, Grace and Sanketi, Pannag and Vuong, Quan and Kollar, Thomas and Burchfiel, Benjamin and Tedrake, Russ and Sadigh, Dorsa and Levine, Sergey and Liang, Percy and Finn, Chelsea},
  title        = {{OpenVLA}: An Open-Source Vision-Language-Action Model},
  booktitle    = {Proceedings of the 8th Conference on Robot Learning (CoRL)},
  pages        = {2679--2713},
  year         = {2024},
  eprint       = {2406.09246},
  archivePrefix= {arXiv}
}

\end{document}